\documentclass[journal,twoside,web]{ieeecolor}
\usepackage{generic}
\usepackage{cite}
\usepackage{amsmath,amssymb,amsfonts}
\usepackage{algorithmic}
\usepackage{graphicx}
\usepackage{textcomp}
\usepackage{booktabs}
\usepackage{multirow}

\usepackage{multirow}
\makeatletter
\AtBeginDocument{\def\normalcolor{\color{black}}}
\let\orig@xsect\@xsect
\def\@xsect#1{\orig@xsect{#1}\normalcolor}
\makeatother

\begin{document}
\title{Behavior-Aligned Causal Transformer for Real-Time Neural Population Decoding}
% \author{Xianheng Wang, and Damien Coyle, \IEEEmembership{Senior Member, IEEE}
% \thanks{Xianheng Wang was with the Bath Institute for the Augmented Human, University of Bath, Bath BA2 7AY, U.K. (e-mail: wangxianh940621@gmail.com).}
% \thanks{}
% \thanks{Damien Coyle is with the Bath Institute for the Augmented Human, Department of Computer Science, University of Bath, Bath BA2 7AY, U.K. (e-mail: dhc30@bath.ac.uk).}
% }

\author{\makebox[\linewidth][c]{Xianheng Wang}%
\thanks{Xianheng Wang was with the Bath Institute for the Augmented Human, University of Bath, Bath BA2 7AY, U.K. (e-mail: wangxianh940621@gmail.com).}}

\maketitle
\thispagestyle{headings}

\begin{abstract}
Behavior-aligned latent dynamical models have demonstrated promising performance and interpretability in neural population decoding. However, their commonly used recurrent architectures may limit the modeling of long-range temporal dependencies. Although recent Transformer-based models facilitate temporal modeling through self-attention, they generally lack the explicit preparatory initial-state encoding. In this paper, we introduce the Behavior-Aligned Causal Transformer (BACT), which integrates a causal Transformer with explicit preparatory initial-state encoding. This design facilitates long-range temporal modeling while retaining the benefits of preparatory modeling. To improve hand velocity decoding, we further incorporate a causal first-order velocity difference penalty into the joint training objective to align predicted and ground-truth velocity changes. Experimental results demonstrate that BACT outperforms representative neural population decoding models in most settings across three Neural Latents Benchmark datasets (i.e., MC\_Maze, MC\_RTT, and Area2\_Bump). Notably, on MC\_Maze, which includes an explicit preparatory phase, BACT achieves the best decoding performance, with velocity $R^2$ values of 91.06\% and 92.11\% and root mean square errors (RMSEs) of 101.95 and 94.70 at 5-ms and 20-ms temporal resolutions, respectively. Beyond decoding performance, causal attention, preparation-only decoding, and latent manifold analyses provide insights into the temporal modeling mechanisms and learned representations of BACT. Complementary ablation studies demonstrate the effectiveness of its key components. Finally, inference latency measurements support the computational feasibility of BACT for real-time brain-computer interface applications. 

\end{abstract}


\section{Introduction}
\label{sec:intro}

Decoding neural population activity from the primate motor cortex (M1/PMd) can advance our understanding of motor control and the development of closed-loop brain-computer interfaces (BCIs)~\cite{gallego2017neural, churchland2012neural,gilja2012high}. When performing reaching movements, primates combine feedforward planning of the intended trajectory with feedback-driven corrections during movement execution~\cite{ames2019simultaneous,archambault2015visually,elsayed2016reorganization}. This motivates the development of neural interfaces that can accurately decode continuous movement kinematics while explicitly distinguishing preparatory motor plans from execution-related corrections~\cite{elsayed2016reorganization,ames2019simultaneous}.

Various neural population modeling methods have been developed over the past decade. Based on their model architectures, they can be broadly categorized into unsupervised latent dynamical models~\cite{Yu2009GPFA, Pandarinath2018LFADS, Keshtkaran2022AutoLFADS}, behavior-aligned latent dynamical models~\cite{Hurwitz2021TNDM,Sani2024DPAD,Kudryashova2025BAND}, and Transformer-based models~\cite{Ye2021NDT, Le2022STNDT, Ye2023NDT2, Azabou2023POYO}. Early methods primarily focused on unsupervised dynamical modeling, such as GPFA~\cite{Yu2009GPFA}, LFADS~\cite{Pandarinath2018LFADS}, and AutoLFADS~\cite{Keshtkaran2022AutoLFADS}, which capture low-dimensional neural dynamics without behavioral supervision. Since behavioral information is not explicitly incorporated into latent representation learning, their performance in downstream kinematic decoding may be limited. 

To address this limitation, behavior-aligned latent dynamical models explicitly incorporate behavioral information into latent representation learning to capture behaviorally relevant neural dynamics. For example, TNDM~\cite{Hurwitz2021TNDM} employs two separate RNNs to model behaviorally relevant and irrelevant dynamical factors. Both sets of factors are used to reconstruct neural activity and only the relevant factors to decode behavior. Instead of separating these factors explicitly, BAND~\cite{Kudryashova2025BAND} jointly optimizes neural reconstruction and behavioral decoding to capture behaviorally relevant neural variability. Although these behavior-aligned models consider behavioral information, they generally adopt recurrent architectures as their backbone, which may limit their ability to capture long-range temporal dependencies. 

Recent advances in neural population decoding have introduced attention mechanisms~\cite{vaswani2017attention,wang2026eegfmauditsystematicevaluationanalysis} for modeling neural population activity~\cite{Ye2021NDT,Le2022STNDT,Ye2023NDT2,Azabou2023POYO}, 
\cite{Ye2025NDT3,Ryoo2025POSSM}. For instance, POYO~\cite{Azabou2023POYO} adopts multiple attention-based blocks to model the population dynamics of neural activity across large-scale neural recordings. However, existing attention-based models often function as general representation learners rather than behavior-aligned models. Since they typically process the entire trial as a single continuous sequence, they do not explicitly model preparatory motor planning and execution-phase feedback separately, as some behavior-aligned models~\cite{Kudryashova2025BAND} do.  Consequently, they may struggle to structurally disentangle feedforward intent from online motor corrections.

\begin{figure*}[t]
\centering
\includegraphics[height=16cm ,width=44cm,angle=0,scale=0.4]{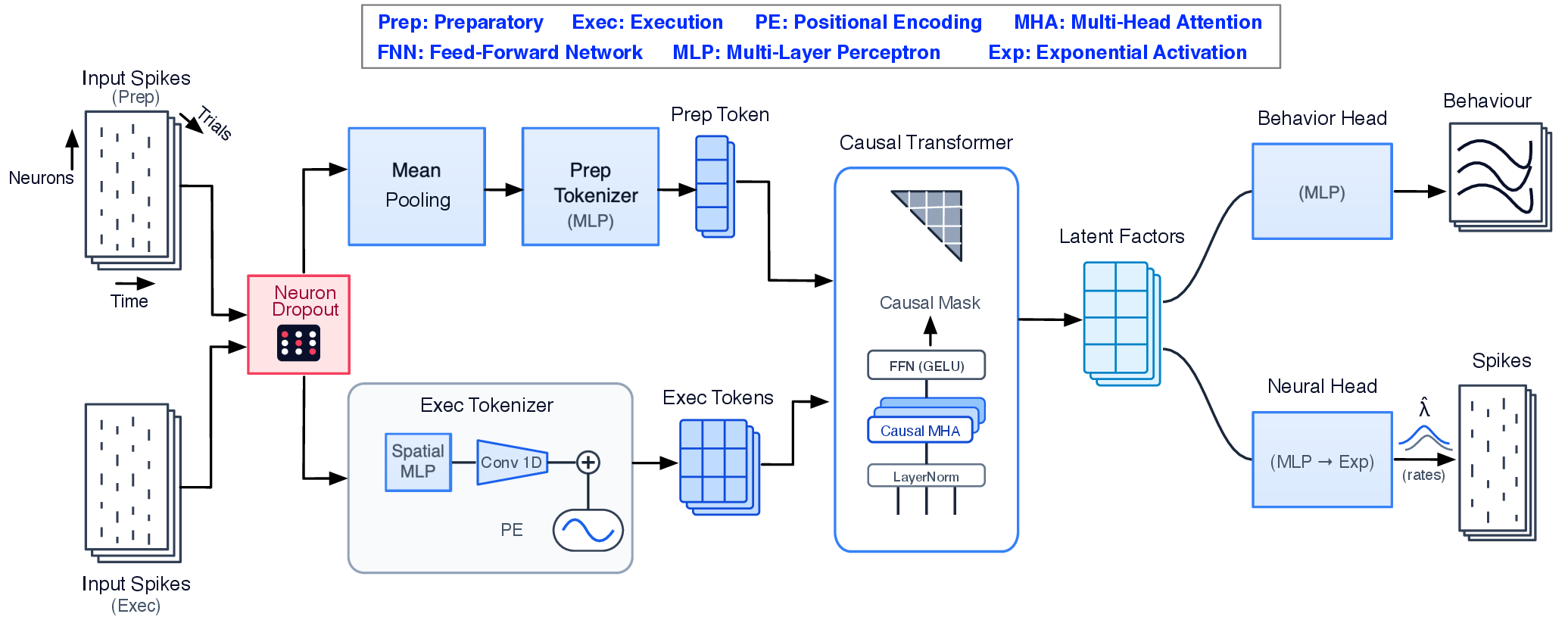}
\caption{Illustration of our BACT. Multi-neuron spike activity from preparatory and execution periods is regularized via neuron dropout. A preparatory tokenizer condenses the preparatory period into an initial condition vector (Prep Token), while an execution tokenizer transforms the execution period into sequential Exec Tokens. Next, a causal Transformer processes the combined sequence to extract latent dynamical factors, which are fed into two separate heads to reconstruct neural activity and decode motor behavior, respectively. Note that this figure illustrates the case with an explicit preparatory period (e.g., MC\_Maze). For tasks without such a period (e.g., MC\_RTT), a learnable static initial-condition token ($g_0 \in \mathbb{R}^{1 \times d}$) is used instead.}
\label{fig_BACT}
\end{figure*}

To enhance the modeling capacity of behavior-aligned methods, we propose a Behavior-Aligned Causal Transformer (BACT), which extends the behavior-aligned framework by integrating a causal self-attention backbone with a causal first-order velocity difference penalty. BACT not only addresses the potential limitations of recurrent architectures in modeling long-range temporal dependencies but also incorporates explicit preparatory initial-state encoding, which is largely overlooked by existing attention-based neural decoders.  Fig.~\ref{fig_BACT} shows the overall structure of our BACT. Our core contributions are as below:

\begin{itemize}

\item We develop \textbf{a self-attention-based backbone with strict upper-triangular masking} to ensure strictly causal sequence decoding. This addresses the sequential processing bottlenecks of RNNs used in existing behavior-aligned models while retaining preparatory information and maintaining the temporal causality required for real-time BCI applications.

\item We incorporate \textbf{a causal first-order velocity difference penalty} into the joint training objective. By matching predicted velocity changes between consecutive time bins to the corresponding ground-truth changes, this regularizer improves velocity decoding accuracy under causal inference.

\item We extensively evaluate BACT against representative neural population modeling methods across three datasets at multiple temporal resolutions. We further investigate its attention interpretability, component effectiveness, latent manifold geometry, and real-time inference feasibility.

\end{itemize}

The remainder of this paper is organized as follows. Section~\ref{sec:format} introduces the proposed BACT. Section~\ref{sec:Exp} describes the datasets and experimental settings. Section~\ref{section_R&D} presents and discusses the experimental results. Finally, Section~\ref{Sec_Conclu} concludes this paper.

\section{Method}
\label{sec:format}

\subsection{Preparatory and Execution Tokenization} 

Given spiking activity during the preparatory period $X_{prep} \in \mathbb{R}^{B \times T_{\text{prep}} \times N}$ and movement execution $X_{exec} \in \mathbb{R}^{B \times T_{\text{exec}} \times N}$, where $B$, $T$ and $N$ represent the batch size, the respective numbers of time bins and the number of held-in neurons,  we first apply neuron dropout~\cite{srivastava2014dropout} by independently masking each neural channel with probability \(p\) across all time bins during training. The dropout probability \(p\) is determined via grid search (Section~\ref{sec:SR&SH}). For clarity, the masked $X_{prep}$ and $X_{exec}$ are denoted as $X'_{prep}$ and $X'_{exec}$ respectively. This encourages the model to capture shared population-level dynamics by reconstructing the original activity of all \(N\) held-in neurons from partially masked inputs.

Then, we adopt different methods to process $X'_{prep}$ and $X'_{exec}$, generating sequence representations $S_{0}$ for our Causal Transformer. Specifically, $X'_{prep}$ is mean-pooled across time bins and mapped via an MLP into a preparatory token $g_{0} \in \mathbb{R}^{B \times 1 \times d}$: 

\begin{equation}
    \mathbf{g}_0 = \text{MLP}_{\text{prep}}\left(\frac{1}{T_{\text{prep}}} \sum_{t=1}^{T_{\text{prep}}} \mathbf{X}'_{\text{prep}}[t]\right)
\end{equation}
For $\mathbf{X}'_{\text{exec}}$, neural channels are first projected to the embedding dimension $d$, followed by a causal depthwise 1D convolution (kernel size $K=3$ with left-only padding) to capture local temporal dynamics without future-step leakage:
\begin{equation}
    \mathbf{E} = \text{CausalConv1D}\left(\text{MLP}_{\text{spatial}}(\mathbf{X}'_{\text{exec}})\right) + \mathbf{PE}
    \label{Eq2}
\end{equation}
where $\text{MLP}_{\text{prep}}$ and $\text{MLP}_{\text{spatial}}$ denote multi-layer perceptrons with layer normalization~\cite{ba2016layer} that map channel spaces into $d$-dimensional representations, and $\mathbf{PE}$ is sinusoidal positional encoding. For simplicity, we omit layer normalization and dropout applied after the convolution and before adding positional encoding in Eq.~\ref{Eq2}. After tokenization, $g_{0}$ and $E$ are merged along the temporal dimension to obtain the combined input sequence $\mathbf{S}_0 = [\mathbf{g}_0 \,\Vert{}\, \mathbf{E}] \in \mathbb{R}^{B \times (1 + T_{\text{exec}}) \times d}$, which serves as the input to the subsequent Causal Neural Transformer.

\subsection{Causal Neural Transformer Backbone}

The sequence $\mathbf{S}_0$ is processed by an $L$-layer Causal Transformer backbone ($H$ heads, Pre-LayerNorm), with optimal values for $L$ and $H$ determined via grid search (Section~\ref{sec:SR&SH}): 

\begin{equation}
\mathbf{S}_L = \text{Transformer}(\mathbf{S}_0)
\end{equation}

To prevent future-step information leakage, self-attention across the sequence length $1 + T_{\text{exec}}$ is constrained by an upper-triangular causal mask $\mathbf{M}$:
\begin{equation}
    \text{Attn}(\mathbf{Q}, \mathbf{K}, \mathbf{V}) = \text{softmax}\left(\frac{\mathbf{Q}\mathbf{K}^\top}{\sqrt{d/H}} + \mathbf{M}\right)\mathbf{V},
\end{equation}
where $\mathbf{M}_{i,j} = 0$ for $j \le i$ and $-\infty$ otherwise. This mask ensures each execution bin attends exclusively to the preparatory condition $\mathbf{g}_0$ and execution steps indexed by $\tau \le t$, naturally integrating feedforward motor plans with causal, feedback-driven observations. Finally, we discard the output corresponding to the preparatory prefix token and project the contextualized execution sequence into low-dimensional latent factors $\mathbf{Z} \in \mathbb{R}^{B \times T_{\text{exec}} \times d_z}$:
\begin{equation}
    \mathbf{Z} = \text{LN}\left(\mathbf{S}_L[:, 1:, :] \mathbf{W}_z + \mathbf{b}_z\right).
\end{equation}

\subsection{Dual Latent Decoding and Objective Function}

Two lightweight task-specific heads then map the latent factors $\mathbf{Z}$ to neural rates and behavior respectively:
\begin{align}
    \hat{\boldsymbol{\lambda}} &= \exp\left(\text{MLP}_{\text{neural}}(\mathbf{Z})\right) \in \mathbb{R}^{B \times T_{\text{exec}} \times N}, \\
    \hat{\mathbf{y}} &= \text{MLP}_{\text{beh}}(\mathbf{Z}) \in \mathbb{R}^{B \times T_{\text{exec}} \times 2},
\end{align}
where \(\hat{\boldsymbol{\lambda}}\) represents the estimated neural firing rates expressed as expected spike counts per time bin and \(\hat{\mathbf{y}}\) denotes the predicted hand velocities. $\text{MLP}_{\text{neural}}$ and $\text{MLP}_{\text{beh}}$ denote 2-layer multi-layer perceptrons with intermediate $\text{ReLU}$ activations. The model is trained end-to-end by minimizing a multi-task joint objective balancing neural reconstruction, behavior supervision, and velocity change alignment:
\begin{equation}
\mathcal{L}_{\text{total}} = \mathcal{L}_{\text{NLL}} + \theta \mathcal{L}_{\text{beh}} + \gamma \mathcal{L}_{\text{deriv}},
\end{equation}
where $\theta$ and $\gamma$ denote balancing hyperparameters.

For neural reconstruction, assuming execution spiking activity $\mathbf{X}_{\text{exec}}$ follows an inhomogeneous Poisson process, we compute the point-process negative log-likelihood: \begin{equation}
\mathcal{L}_{\text{NLL}} = \frac{1}{B T_{\text{exec}} N} \sum_{b, t, n} \left( \hat{\lambda}_{b,t,n} - X_{b,t,n} \log(\hat{\lambda}_{b,t,n} + \epsilon) \right),
\end{equation} where \(\hat{\lambda}_{b,t,n}\) and \(X_{b,t,n}\) denote the estimated and observed spike counts, respectively, for neuron \(n\) at time bin \(t\) in trial \(b\), and \(\epsilon=10^{-7}\) is a numerical stability constant. For behavior supervision, predicted kinematics are optimized via Mean Squared Error (MSE) against ground-truth velocities $\mathbf{y} \in \mathbb{R}^{B \times T_{\text{exec}} \times D}$ (where $D = 2$ denotes 2D hand velocity):
\begin{equation}
\mathcal{L}_{\text{beh}} = \frac{1}{B T_{\text{exec}} D} \sum_{b,t} \|\hat{\mathbf{y}}_{b,t} - \mathbf{y}_{b,t}\|_2^2,
\end{equation}
where $\mathbf{y}_{b,t}$ and $\hat{\mathbf{y}}_{b,t}$ denote the true and predicted velocity vectors for trial $b$ at time bin $t$. Finally, since optimizing pointwise MSE treats each time bin independently, we incorporate a causal first order difference penalty matching consecutive velocity changes. It is defined via first order temporal differences $\Delta \mathbf{y}_{b,t} = \mathbf{y}_{b,t} - \mathbf{y}_{b,t-1}$ and $\Delta \hat{\mathbf{y}}_{b,t} = \hat{\mathbf{y}}_{b,t} - \hat{\mathbf{y}}_{b,t-1}$:
\begin{equation}
\mathcal{L}_{\mathrm{deriv}} =
\frac{1}{B(T_{\mathrm{exec}}-1)D}
\sum_{b=1}^{B}
\sum_{t=2}^{T_{\mathrm{exec}}}
\left\|
\Delta\hat{\mathbf{y}}_{b,t}
- \Delta\mathbf{y}_{b,t}
\right\|_2^2.
\end{equation}
This regularizer constrains step-to-step velocity transitions strictly using causal predictions, improving velocity reconstruction accuracy at fine temporal resolutions.

\section{Experiments}
\label{sec:Exp}

Before discussing the experimental results, we first introduce the three benchmark datasets used in our evaluation (see Section~\ref{sec:datasets}). Then, Section~\ref{sec:Dataprocess} presents our data preprocessing strategies and evaluation protocol. Finally, we describe the two main evaluation metrics in Section~\ref{sec:evaluation_metrics}.

\subsection{Datasets}
\label{sec:datasets}

To evaluate the proposed BACT across diverse neural dynamics and behavioral paradigms, we employ three benchmark datasets from the Neural Latents Benchmark (NLB ’21)~\cite{pei2021neural}.

\vspace{0.5em}

\noindent\textbf{MC\_Maze}~\cite{churchland2012neural}: This dataset contains 2,869 trials with recordings from 182 neurons in the primary motor cortex (M1) and dorsal premotor cortex (PMd) during a maze-reaching task, in which a monkey performs reaches across 108 behavioral task configurations. Hand kinematics are recorded simultaneously with neural activity. Each trial spans approximately 700 ms, capturing both preparatory and movement-execution phases.

\vspace{0.5em}

\noindent\textbf{MC\_RTT}~\cite{odoherty2018superior}: It contains 1351 segmented 600 ms trials with recordings from 130 neurons in M1 during a random target reaching task. The task involves continuous reaches between targets at varying locations, without delay periods. Hand kinematics are recorded simultaneously with neural activity. 

\noindent\textbf{Area2\_Bump}~\cite{chowdhury2020area}: It contains 462 trials with recordings from 65 neurons in Brodmann’s area 2 of the somatosensory cortex during a visually guided center-out reaching task. In approximately 50\% of trials, the monkey’s arm is unexpectedly perturbed in a random direction before the reach cue, eliciting sensory-driven corrective responses. Hand kinematics and perturbation information are recorded simultaneously with neural activity.

\begin{figure*}[t]
\centering
\includegraphics[height=15cm ,width=44cm,angle=0,scale=0.4]{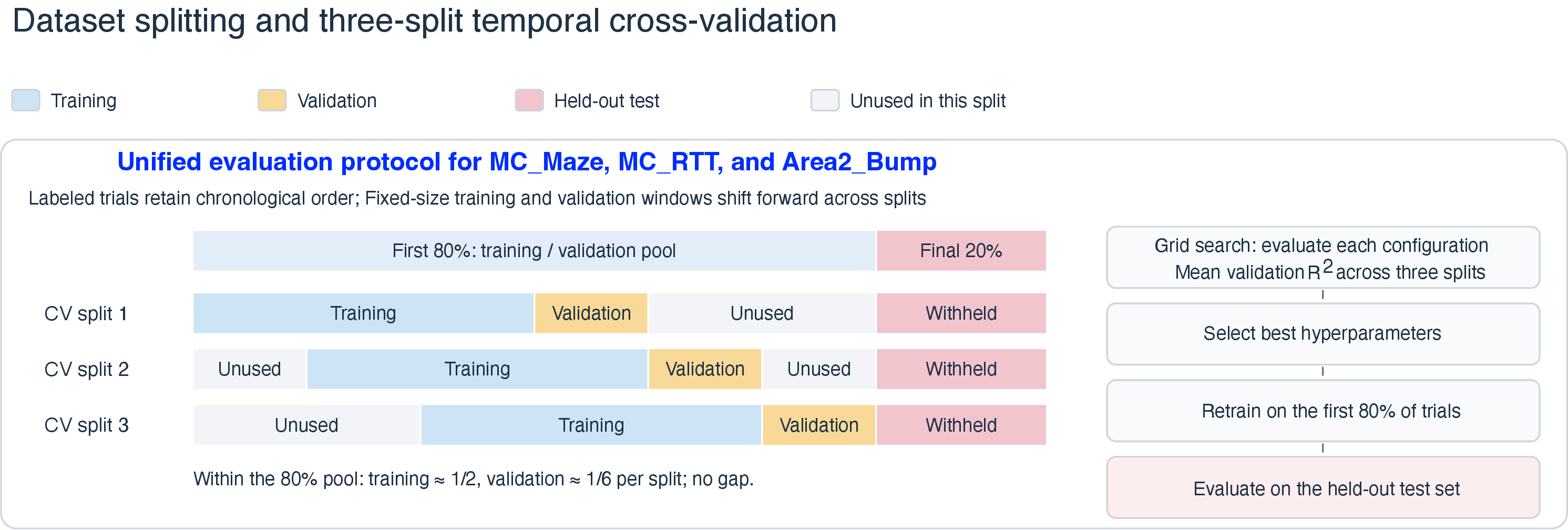}
\caption{Illustration of the evaluation protocol for MC\_Maze, MC\_RTT, and Area2\_Bump, including data splitting and detailed evaluation steps. }
\label{fig_EM}
\end{figure*}

\subsection{Data Processing and Evaluation Protocols}
\label{sec:Dataprocess}

This subsection describes data preprocessing, the evaluation protocol, and implementation details. 

\vspace{0.5em}
\noindent\textbf{Dataset preprocessing.} We processed all three datasets at two temporal resolutions by using 5-ms and 20-ms bins, while keeping the same trial definitions and alignment windows. For MC\_Maze, trials are aligned to movement onset over
$-250$ to $450$~ms. Integer truncation of the preparatory
bin count yields 50 preparatory and 90 execution bins
at 5-ms resolution and 12 preparatory and 23 execution
bins at 20-ms resolution. For MC\_RTT, continuous recordings were segmented into predefined 600-ms trials, from which neural activity and corresponding 2-D velocity were extracted. For Area2\_Bump, trials were aligned to movement onset over -100 to 500 ms, with invalid or incomplete trials excluded. In all datasets, we used binned spike counts from held-in neurons as neural inputs and the corresponding 2-D hand velocity as the behavioral target. Following the predefined neuron splits of NLB ’21~\cite{pei2021neural}, we used 137, 98, and 49 held-in neurons for MC\_Maze, MC\_RTT, and Area2\_Bump, respectively. Only complete trials with available behavioral labels were retained for training and evaluation.

\vspace{0.5em}
\noindent\textbf{Evaluation protocol.} For all three datasets, we preserve the chronological order of trials and reserve the final 20\% of available labeled trials for testing. Grid-search hyperparameter selection~\cite{bergstra2012random} uses three-split temporal cross-validation~\cite{cerqueira2020evaluating} on the remaining 80\%, with fixed-size training and validation windows shifted forward across splits. This strategy ensures that training trials always precede validation trials while maintaining consistent training and validation set sizes across splits. The configuration with the best mean validation performance is retrained on the full training/validation trials and evaluated on the held-out test set. Fig.~\ref{fig_EM} illustrates the evaluation 
protocols for three datasets. To ensure a fair comparison, all baseline models are evaluated using the same protocol described above. Search spaces and the selected dataset-specific hyperparameters for our BACT are reported in the following subsections.

\vspace{0.5em}

\noindent\textbf{Implementation details.} We train BACT using AdamW~\cite{loshchilov2019decoupled}
with cosine annealing and gradient norm clipping at 1.0.
Cross-validation training is limited to 80 epochs for
MC\_Maze and 150 for MC\_RTT and Area2\_Bump. For the
latter two datasets, we additionally apply 10-epoch
linear warm-up, random spike masking ($p=0.15$), and
exponential moving average (EMA) evaluation (decay 0.99).
BACT is implemented using PyTorch~\cite{paszke2019pytorch}.
All training and evaluation experiments are conducted
on a server equipped with eight NVIDIA GeForce RTX
3090 GPUs, each with 24 GB of memory.

\noindent\textbf{Models.}
We use five representative neural decoding models as baselines,
including LFADS~\cite{Pandarinath2018LFADS},
TNDM~\cite{Hurwitz2021TNDM},
POYO-SS~\cite{Azabou2023POYO},
BAND~\cite{Kudryashova2025BAND}, and
POSSM-GRU-SS~\cite{Ryoo2025POSSM}.
These baselines cover all three categories of neural
population modeling methods discussed in the Introduction section,
including unsupervised latent dynamical models,
behavior-aligned latent dynamical models, and
Transformer-based models.

\begin{table*}[t]
\centering
\footnotesize
\caption{Comparison of 2D Hand Velocity Decoding Performance ($\text{vel } R^2$, $\% \uparrow$; $\text{vel RMSE}$, $\text{mm/s} \downarrow$) across NLB Datasets at 20-ms and 5-ms Resolutions.}
\label{tab:nlb_results}
\setlength{\tabcolsep}{8pt}
\begin{tabular}{llcccccc}
\toprule
\multirow{2}{*}{\textbf{Dataset}} & \multirow{2}{*}{\textbf{Method}} & \multicolumn{3}{c}{\textbf{20-ms bins}} & \multicolumn{3}{c}{\textbf{5-ms bins}} \\
\cmidrule(lr){3-5} \cmidrule(lr){6-8}
 & & \textbf{Params} & \textbf{vel $R^2$ ($\uparrow$)} & \textbf{vel RMSE ($\downarrow$)} & \textbf{Params} & \textbf{vel $R^2$ ($\uparrow$)} & \textbf{Vel RMSE ($\downarrow$)} \\
\midrule
\multirow{4}{*}{\texttt{MC\_Maze}}
 & LFADS                   & 299.35K & 85.22\%                  & 129.61               & 253.07K &  86.97\%                  & 123.07                 \\
 & TNDM                   & 449.31K & 85.69\%                 & 127.55                 & 460.12K & 82.21\%                  & 143.82                 \\
 & POYO-SS                & 217.47K & 91.89\%          & 96.00           & 844.55K & 88.57\%          & 115.28          \\
 & BAND                   & 556.91K & 85.53\%          & 128.28          & 452.80K & 82.81\%          & 141.36          \\
 & POSSM-GPU-SS                   & 1.190M & 91.25\%          & 99.73          & 1.190M & 91.00\%          & 102.27          \\
 & \textbf{BACT (Ours)}   & 1.804M & \textbf{92.11\%} & \textbf{94.70}  & 1.772M & \textbf{91.06\%} & \textbf{101.95} \\
\midrule
\multirow{4}{*}{\texttt{MC\_RTT}} 
 & LFADS                   & 226.86K & 49.88\%                  & 51.13               & 220.59K & 42.34\%                  & 54.86                \\
& TNDM                   & 440.12K &  52.78\%                & 49.63                & 397.86K & \textbf{54.53\%}                  & \textbf{48.72}                \\
 & POYO-SS                & 674.43K & 55.89\% & 47.97  & 839.55K & 52.52\%          & 49.79           \\
 & BAND                   & 523.70K & 52.92\%          & 49.56           & 523.70K & 52.98\% & 49.54  \\
 & POSSM-GPU-SS                   & 576.0K & 53.93\%          & 49.02           & 675.07K & 47.15\% & 52.44  \\
 & \textbf{BACT (Ours)}   & 1.688M & \textbf{56.74\%}          & \textbf{47.50}           & 434.72K & 51.59\%          & 50.27           \\
\midrule
\multirow{4}{*}{\texttt{Area2\_Bump}\textsuperscript{*}} 
 & LFADS                   & 226.04K & 83.79\%                  & 60.96                &  226.04K & 78.58\%                  & 70.14                \\
 & TNDM                   & 223.24K & 74.23\%                  & 76.87                & 414.98K & 44.03\%                  & 113.37                 \\
 & POYO-SS                & 170.24K & 83.57\%          & 61.37            & 668.29K & \textbf{81.15\%}          & \textbf{65.78}            \\
 & BAND                   & 462.32K & 74.39\%          & 76.62            & 338.63K & 65.42\%          & 89.12            \\
 & POSSM-GPU-SS                   & 409.28K & 80.92\%          & 66.14            & 783.75K & 75.05\%          & 75.69            \\
 & \textbf{BACT (Ours)}   & 1.636M & \textbf{85.07\%} & \textbf{58.50}   & 1.110M & 74.80\% & 76.06   \\
\bottomrule
\end{tabular}

\vspace{4pt}
\parbox{0.85\textwidth}{\scriptsize \textsuperscript{*}For \texttt{Area2\_Bump}, \textbf{vel $R^2$} and \textbf{vel RMSE} denote overall test performance. Hand velocity is measured in $\text{mm/s}$, so \textbf{vel RMSE} is reported in $\text{mm/s}$. Best results in each column are in \textbf{bold}.}
\end{table*}

\subsection{Evaluation Metrics}
\label{sec:evaluation_metrics}

We assess behavioral decoding performance using hand velocity $R^2$ ($\mathrm{vel}\ R^2$) and velocity root mean square error ($\mathrm{vel\ RMSE}$). Higher $\mathrm{vel}\ R^2$ and lower $\mathrm{vel\ RMSE}$ indicate better performance.

\vspace{4pt}

\textbf{Velocity $R^2$.}
The coefficient of determination ($R^2$) is widely
used to evaluate behavioral decoding performance
\cite{pei2021neural,glaser2020machine}.
We compute velocity $R^2$ by comparing predicted
and ground-truth two-dimensional hand velocities
on held-out test trials:
\begin{equation}
R^2 =
1 -
\frac{\sum_{i,t,d}(y_{i,t,d}-\hat{y}_{i,t,d})^2}
{\sum_{i,t,d}(y_{i,t,d}-\bar{y}_{d})^2},
\end{equation}
where $i$, $t$, and $d$ index trials, time bins, and velocity
dimensions, respectively. Here, $\bar{y}_{d}$ denotes the mean
test velocity in dimension $d$. Errors and total variation
are summed across both dimensions.

\textbf{vel RMSE.} To evaluate physical decoding error in the original velocity units, we additionally report $\mathrm{vel\ RMSE}$~\cite{zhuang2010decoding}:
\begin{equation}
\mathrm{vel\ RMSE} =
\sqrt{
\frac{1}{2NT}
\sum_{i=1}^{N}
\sum_{t=1}^{T}
\left\| \hat{\mathbf{y}}_{i,t} - \mathbf{y}_{i,t} \right\|_{2}^{2}
},
\end{equation}
where $\mathbf{y}_{i,t} \in \mathbb{R}^{2}$ and $\hat{\mathbf{y}}_{i,t} \in \mathbb{R}^{2}$ denote the ground-truth and decoded 2D hand velocities at execution time bin $t \in \{1,\dots,T\}$ for test trial $i \in \{1,\dots,N\}$. Lower $\mathrm{vel\ RMSE}$ indicates more accurate velocity predictions.

All available held-in neurons are used as model inputs across the three datasets, and hyperparameters are strictly selected using validation $\mathrm{vel}\ R^2$ before evaluating on the held-out test set.

\section{Results and Discussion}
\label{section_R&D}

In this section, Section~\ref{Sec_PerformBench} first presents the kinematic decoding performance of the proposed BACT and representative baseline models across datasets and temporal resolutions. Then, we conduct an interpretability analysis to investigate BACT's Causal Transformer in Section~\ref{Sec_interAnalysis}. Next, we perform ablation studies to evaluate the contribution of key components of BACT to performance in Section~\ref{Sec_ASBACT}, and conduct a latent manifold analysis to examine both BACT and BAND in Section~\ref{Sec_LAM}. To evaluate the real-time inference feasibility of BACT, Section~\ref{Sec_RT_infer} conducts an online inference latency analysis. Finally, we report the hyperparameter search space used to tune BACT and the selected hyperparameters across datasets and temporal resolutions for reproducibility in Section~\ref{sec:SR&SH}.

\subsection{Kinematic Decoding Performance Across NLB Benchmarks}

\label{Sec_PerformBench}

As shown in Table~\ref{tab:nlb_results}, BACT achieves the highest vel $R^2$ and lowest vel RMSE among all evaluated models on MC\_Maze at both resolutions, with $R^2$ of 92.11\% and 91.06\% and RMSE of 94.70 and 101.95 at 20-ms and 5-ms resolutions, respectively. These results validate that BACT effectively bridges preparatory motor planning and online movement execution across temporal resolutions. For the other two tasks without an explicit preparatory phase (MC\_RTT and Area2\_Bump), our BACT maintains strong performance at the 20-ms resolution with a vel $R^2$ of 56.74\% (RMSE: 47.50 mm/s) on MC\_RTT and 85.07\% (RMSE: 58.50 mm/s) on Area2\_Bump, outperforming all evaluated baseline models. This demonstrates that BACT can remain effective even when adopting a static initial-condition token. However, although BACT remains competitive at the finer 5-ms resolution, it is no longer the top-performing model. This is likely because BACT’s binned causal attention becomes more sensitive to the high spike sparsity at 5-ms resolution without a preparatory token to establish an initial attention context.

% BACT (Binned Causal Attention): Self-attention computes dot-product similarities directly between individual time-bin tokens. Without a strong, dense Prep token ($g_0$) to anchor early attention weights, the attention mechanism must attend directly to sparse, noisy 5-ms tokens, making it easier to overfit or jitter on single-bin spike fluctuations.

\subsection{Interpretability Analysis: Causal Attention and Preparation-Only Decoding}

\label{Sec_interAnalysis}

\begin{figure*}[!htbp]
\centering
\includegraphics[height=18cm ,width=44cm,angle=0,scale=0.4]{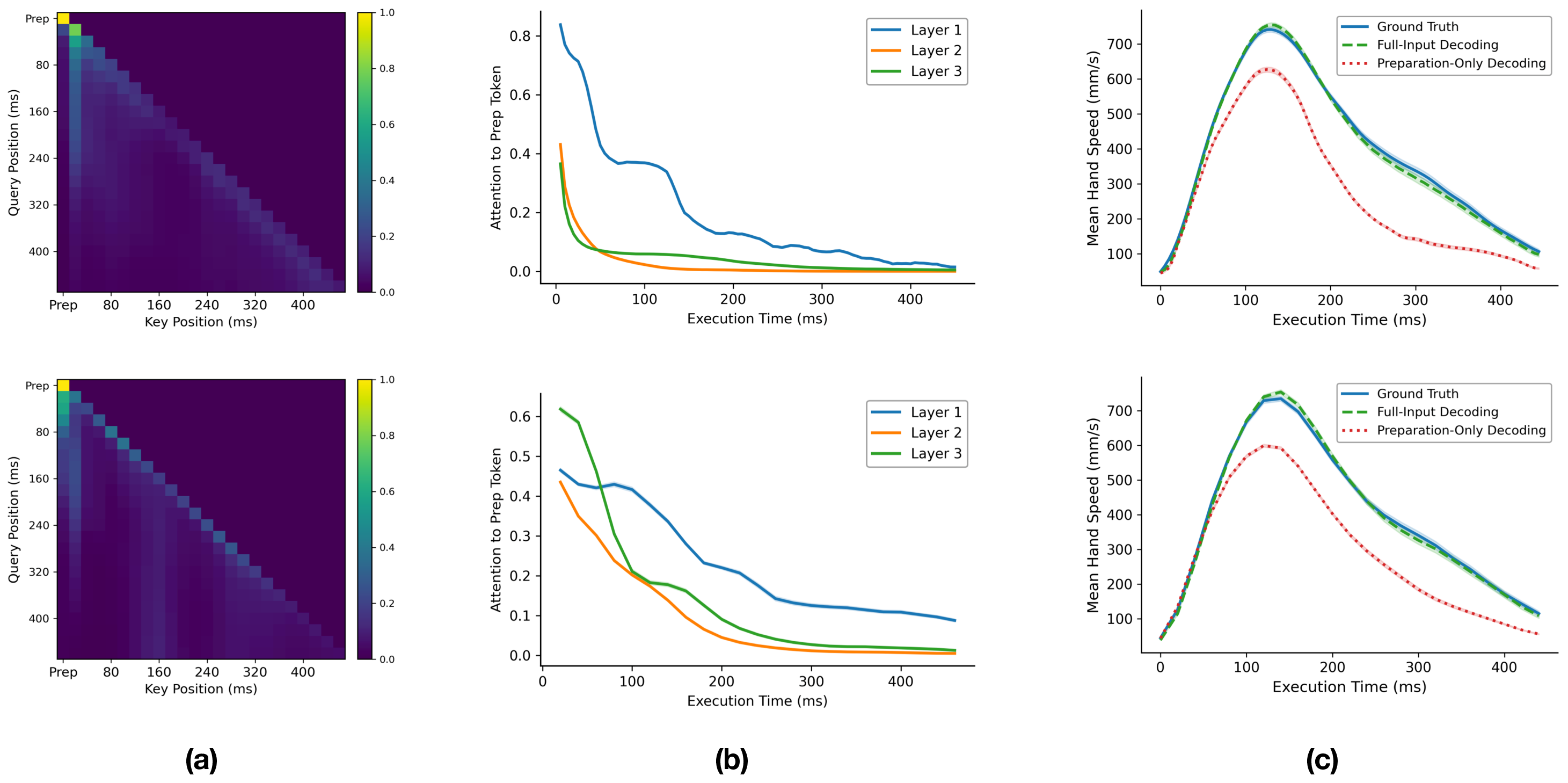}
\caption{Causal attention and preparation-only decoding analysis of BACT on MC\_Maze at 5-ms (top row) and 20-ms (bottom row) bin resolutions. (a) Causal attention heatmaps of the final Transformer layer averaged across attention heads and held-out test trials. (b) Mean attention weight assigned to the preparatory token over execution time for each Transformer layer averaged across attention heads and held-out test trials. (c) Mean hand speed ($\pm$ standard error of the mean) across all held-out test trials comparing ground truth, full-input decoding, and preparation-only decoding without execution spikes.}
\label{fig_AM&OPT}
\end{figure*}

To further investigate how BACT's Causal Transformer integrates the preparatory phase and leverages execution-phase neural activity to refine kinematic predictions, we analyzed its internal attention patterns and preparation-only decoding behavior in MC\_Maze at 5- and 20-ms resolutions (see Fig.~\ref{fig_AM&OPT}). First, as shown in causal attention heatmaps (see Fig.~\ref{fig_AM&OPT} (a)), attention weights are initially concentrated on the preparatory token around movement onset before progressively shifting toward the lower-triangular diagonal, indicating a transition from initial-state conditioning to local temporal integration of recent execution spikes. Second, across all Transformer layers (see Fig.~\ref{fig_AM&OPT} (b)), attention to the preparatory token reaches its peak at onset and generally decreases over time, while Layer 1 retains preparatory information longer than deeper layers. Third, Fig.~\ref{fig_AM&OPT} (c) evaluates the contribution of execution-phase neural activity by comparing full-input and preparation-only decoding, where execution-phase spike inputs are set to zero while retaining the preparatory token and positional encoding. Although preparation-only decoding closely follows ground-truth speed at the beginning of the reach (approximately the first 50 ms), it subsequently diverges and undershoots peak speed, whereas full-input decoding tracks ground truth throughout the entire movement. Together, these results confirm that BACT uses the preparatory token to initiate decoding and relies on ongoing execution spikes to sustain and refine the velocity predictions.

\begin{table*}[!htbp]
\centering
\caption{Component ablation of BACT on \texttt{MC\_Maze} across five random seeds. Values report mean changes ($\Delta R^2$ in \% and $\Delta\text{RMSE}$ in mm/s) relative to Full BACT. Structural ablations replace the causal Transformer with a depth-matched pointwise residual MLP, the preparatory token $\mathbf{g}_0$ with a static learnable embedding, and the depthwise temporal convolution with a $1 \times 1$ convolution. Significance is assessed via two-tailed paired $t$-tests ($^{*}p < 0.05$, $^{**}p < 0.01$).}
\label{tab:bact_ablation}
\normalsize % Change to \small, \large, etc. as needed
\begin{tabular}{l cc cc}
\toprule
\multirow{2}{*}{\textbf{Ablated Component}} & \multicolumn{2}{c}{\textbf{5-ms Bins}} & \multicolumn{2}{c}{\textbf{20-ms Bins}} \\
\cmidrule(lr){2-3} \cmidrule(lr){4-5}
 & \textbf{$\Delta R^2$ (\%)} & \textbf{$\Delta$RMSE} & \textbf{$\Delta R^2$ (\%)} & \textbf{$\Delta$RMSE} \\
\midrule
w/o Causal Transformer & $-44.17^{**}$ & $+146.87^{**}$ & $-17.51^{**}$ & $+74.98^{**}$ \\
w/o Preparatory Token & $-5.40^{**}$ & $+27.29^{**}$ & $-3.58^{**}$ & $+19.37^{**}$ \\
w/o Neuron Dropout & $-2.09^{**}$ & $+11.31^{**}$ & $-1.33^{**}$ & $+7.64^{**}$ \\
w/o Depthwise Temporal Conv & $-0.60$ & $+3.36$ & $-0.07$ & $+0.42$ \\
w/o Positional Encoding & $-0.45$ & $+2.53$ & $-0.90^{**}$ & $+5.23^{**}$ \\
w/o Temporal-Diff Loss ($\mathcal{L}_{\text{deriv}}$) & $-0.22^{*}$ & $+1.23^{*}$ & --$^{\dagger}$ & --$^{\dagger}$ \\
w/o Neural Reconstruction & $-0.08$ & $+0.42$ & $-0.06^{*}$ & $+0.37^{*}$ \\
\bottomrule
\end{tabular}

\vspace{4pt}
\footnotesize $^{\dagger}$Hyperparameter tuning selects $\gamma = 0$ at 20-ms resolution, disabling $\mathcal{L}_{\text{deriv}}$ in Full BACT.
\end{table*}

\subsection{Ablation Study of BACT}
\label{Sec_ASBACT}

To evaluate the effectiveness of key components in BACT, we conduct a series of ablation studies on MC\_Maze. As shown in Table~\ref{tab:bact_ablation}, replacing causal Transformer with a depth-matched residual MLP leads to substantial performance degradation, with $\Delta R^{2}$ = -44.17\% and $\Delta$RMSE = +146.87 at 5-ms bins, and $\Delta R^{2}$ = -17.51\% and $\Delta$RMSE = +74.98 at 20-ms bins. Similarly, ablating the preparatory token and neuron dropout also causes significant decreases in model performance ($p < 0.01$) in both bins. Although replacing the depthwise temporal convolutional layer with a $1 \times 1$ convolution leads to slight performance degradation, the difference is not statistically significant ($p > 0.05$). Finally, removing positional encoding, the temporal-difference loss ($\mathcal{L}_{\text{deriv}}$), or neural reconstruction consistently degrades decoding accuracy across evaluated settings. Statistically significant performance degradation (\(p<0.05\)) is observed when removing \(\mathcal{L}_{\mathrm{deriv}}\) at 5-ms resolution (\(\Delta R^2=-0.22\%\)) and when removing positional encoding (\(\Delta R^2=-0.90\%\)) or neural reconstruction (\(\Delta R^2=-0.06\%\)) at 20-ms resolution.

\begin{figure*}[!htbp]
\centering
\includegraphics[height=11cm ,width=40cm,angle=0,scale=0.4]{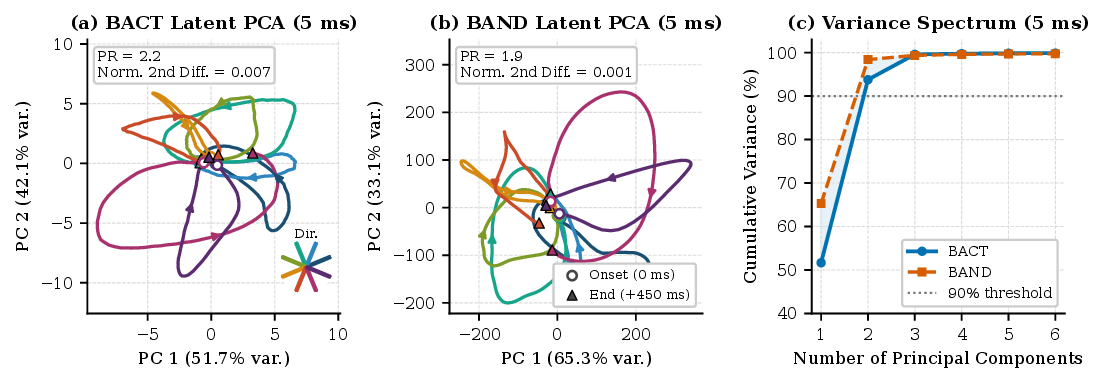}
\caption{Latent manifold analysis of BACT and BAND on MC\_Maze at 5-ms bin resolution. (a) PCA projections of the latent representations of BACT and (b) BAND on the held-out MC\_Maze test set. (c) Cumulative variance across the leading six principal components. Inset boxes in (a) and (b) report the Participation Ratio (PR)~\cite{altan2021estimating}, calculated as $\mathrm{PR} = (\sum_i \lambda_i)^2 / \sum_i \lambda_i^2$, where $\lambda_i$ denotes the $i$-th PCA eigenvalue, and variance-normalized second-order latent differences~\cite{eilers2003perfect}, calculated as the mean squared second-order temporal difference divided by the total latent variance. Note that the latent coordinate scales differ between the two architectures due to their different normalization mechanisms. BACT applies LayerNorm at the latent bottleneck, producing more compact latent representations, whereas BAND uses an unnormalized linear factor projection, resulting in larger latent coordinate magnitudes associated with its velocity prediction scale (mm/s).}
\label{fig_latent_PCA}
\end{figure*}

\begin{figure*}[!htbp]
\centering
\includegraphics[height=11cm ,width=40cm,angle=0,scale=0.4]{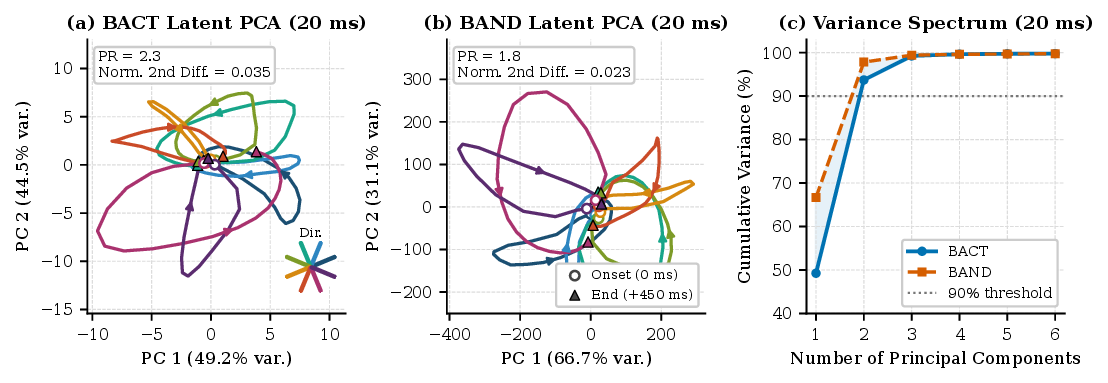}
\caption{Latent manifold analysis of BACT and BAND on MC\_Maze at 20 ms bin resolution. (a) PCA projections of the latent representations of BACT and (b) BAND on the held-out MC\_Maze test set. (c) Cumulative variance across the leading six principal components.}
\label{fig_latent_PCA20}
\end{figure*}

\begin{figure*}[!htbp]
\centering
\includegraphics[height=15cm ,width=32cm,angle=0,scale=0.4]{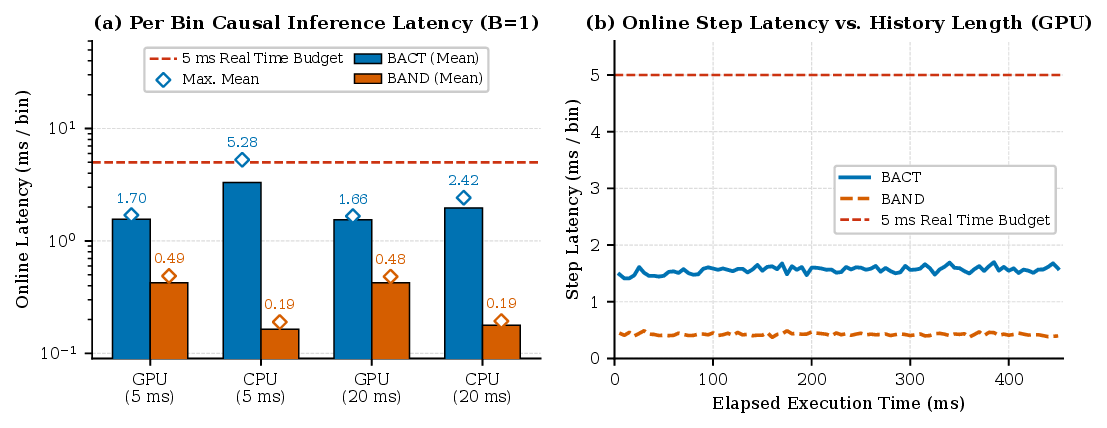}
\caption{Online inference latency analysis of BACT and BAND on MC\_Maze ($B=1$), which is measured on an NVIDIA GeForce RTX 3090 GPU and an AMD EPYC 7443 24-core CPU. (a) Mean per-bin latency (bars) and maximum mean per-bin latency across time steps (diamonds) at 5-ms and 20-ms resolutions relative to the 5-ms real-time budget. (b) Step-by-step GPU latency across the 450 ms execution window at 5-ms resolution ($T=90$).}
\label{fig_RTInfer}
\end{figure*}

\subsection{Latent Manifold Analysis.}
\label{Sec_LAM}

To further investigate the latent representations learned by BACT, we adopt Principal Component Analysis (PCA)~\cite{jolliffe2016principal} to project the latent representations of BACT onto the leading PCs on the test set of MC\_Maze (see Fig.~\ref{fig_latent_PCA} (a) and Fig.~\ref{fig_latent_PCA20} (a)). Since BAND is also designed to model the preparatory and execution phases separately but employs a recurrent GRU architecture, we also evaluate this model for comparison (see Fig.~\ref{fig_latent_PCA} (b) and Fig.~\ref{fig_latent_PCA20} (b)). Furthermore, we plot the cumulative variance across the leading six principal components to examine how much latent variance is captured as additional components are included (see Fig.~\ref{fig_latent_PCA} (c) and Fig.~\ref{fig_latent_PCA20} (c)). Based on the results, we have several observations. First, BACT produces a more balanced variance distribution between PC 1 (51.7\% at 5 ms and 49.2\% at 20 ms) and PC 2 (42.1\% at 5 ms and 44.5\% at 20 ms), with the Participation Ratio (PR) values of 2.2 at 5 ms and 2.3 at 20 ms, indicating a higher effective dimensionality. In contrast, BAND exhibits greater variance along PC 1 (65.3\% at 5 ms and 66.7\% at 20 ms) than PC 2 (33.1\% at 5 ms and 31.1\% at 20 ms), accompanied by lower PR values (1.9 at 5 ms and 1.8 at 20 ms). Second, BAND exhibits lower variance-normalized second-order latent differences than BACT (0.001 vs. 0.007 at 5 ms; 0.023 vs. 0.035 at 20 ms), which may reflect the temporal smoothing introduced by recurrent GRU updates. Third, the cumulative variance curves (Fig.~\ref{fig_latent_PCA} (c) and Fig.~\ref{fig_latent_PCA20} (c)) show that both BACT and BAND capture over 90\% of the latent variance within the first two PCs and over 99\% within the first three PCs. These results suggest that both models learn predominantly low-dimensional representations, with BACT exhibiting a more balanced variance distribution across the leading PCs.

\subsection {Real-Time Inference Feasibility}
\label{Sec_RT_infer}

We further conduct an online inference latency analysis of BACT and BAND to evaluate the real-time feasibility of the proposed BACT. As shown in Fig.~\ref{fig_RTInfer} (a), although BACT exhibits higher mean per-bin inference latency than BAND on both CPU and GPU at 5-ms and 20-ms resolutions, its mean per-bin latency remains below the 5-ms real-time budget in all cases. For the maximum mean per-bin latency across time steps at both temporal resolutions, only BACT on CPU at the 5-ms resolution slightly exceeds the 5-ms real-time budget, reaching approximately 5.28 ms. Fig.~\ref{fig_RTInfer} (b) shows that BACT maintains per-step GPU latency well below the 5-ms real-time budget throughout the execution window. These experimental results demonstrate the practical potential of our BACT for real-time neural population decoding.        

\begin{table}[t]
\centering
\caption{Shared hyperparameter search space for BACT across
all three datasets at 5-ms and 20-ms temporal resolutions.
Single-element sets denote fixed hyperparameters.}
\label{tab:bact_search_space}
\small
\begin{tabular}{ll}
\toprule
Hyperparameter & Search space \\
\midrule
Model dimension 
    & $\{128, 256\}$ \\
Attention heads
    & $\{4\}$ \\
Transformer layers 
    & $\{2, 3\}$ \\
Latent dimension
    & $\{64, 128\}$ \\
Dropout rate
    & $\{0.1\}$ \\
Neuron dropout rate 
    & $\{0, 0.1\}$ \\
Behavioral loss weight 
    & $\{1, 3, 5\}$ \\
Temporal-difference loss weight 
    & $\{0, 0.1\}$ \\
Learning rate 
    & $\{10^{-3}, 10^{-4}\}$ \\
Batch size 
    & $\{32, 64\}$ \\
Weight decay 
    & $\{10^{-3}\}$ \\
\bottomrule
\end{tabular}
\end{table}

\begin{table}[t]
\centering
\caption{Selected BACT hyperparameters across datasets and bin widths (ms), chosen by mean validation velocity $R^2$ over three temporal splits. Rows report model dimension ($d_{\text{model}}$), number of attention heads (Attn. heads), Transformer layers, latent manifold dimension ($d_z$), token dropout rate, neuron dropout rate (Neuron drop.), behavioral loss weight ($\theta$), temporal-difference loss weight ($\gamma$), learning rate (Learn. rate), batch size, weight decay, and rounded mean best-validation training epochs.}
\label{tab:bact_SH}
\footnotesize
\setlength{\tabcolsep}{3.2pt}
\begin{tabular}{lcccccc}
\toprule
& \multicolumn{2}{c}{MC\_Maze}
& \multicolumn{2}{c}{MC\_RTT}
& \multicolumn{2}{c}{Area2\_Bump} \\
\cmidrule(lr){2-3}
\cmidrule(lr){4-5}
\cmidrule(lr){6-7}
Hyperparameter
& 5-ms & 20-ms
& 5-ms & 20-ms
& 5-ms & 20-ms \\
\midrule
$d_{\text{model}}$
    & 256 & 256 & 128 & 256 & 256 & 256 \\
Attn. heads
    & 4 & 4 & 4 & 4 & 4 & 4 \\
Layers
    & 3 & 3 & 3 & 3 & 2 & 3 \\
$d_z$
    & 64 & 128 & 64 & 128 & 64 & 64 \\
Dropout
    & 0.1 & 0.1 & 0.1 & 0.1 & 0.1 & 0.1 \\
Neuron drop.
    & 0.1 & 0.1 & 0 & 0 & 0.1 & 0 \\
$\theta$
    & 1 & 1 & 3 & 3 & 5 & 5 \\
$\gamma$
    & 0.1 & 0 & 0.1 & 0 & 0.1 & 0 \\
Learn. rate
    & $10^{-3}$ & $10^{-3}$
    & $10^{-3}$ & $10^{-3}$
    & $10^{-3}$ & $10^{-3}$ \\
Batch size
    & 32 & 32 & 64 & 64 & 32 & 32 \\
Weight decay
    & $10^{-3}$ & $10^{-3}$
    & $10^{-3}$ & $10^{-3}$
    & $10^{-3}$ & $10^{-3}$ \\
\midrule
Train epochs
    & 73 & 76 & 85 & 106 & 110 & 120 \\
\bottomrule
\end{tabular}
\end{table}

\subsection{Search Range and Selected Hyperparameters}
\label{sec:SR&SH}

\color{black}

In this subsection, we present the selected hyperparameters from a predefined search space for the proposed BACT across datasets and temporal resolutions. To avoid high computational costs, we only search several key model and training hyperparameters. Table~\ref{tab:bact_search_space} shows the search space, covering key parameters such as batch size, learning rate, the number of attention heads, and latent dimension. Table~\ref{tab:bact_SH} presents the final selected hyperparameters.

\section{Conclusion}
\label{Sec_Conclu}

In this paper, we introduce BACT, a causal Transformer-based framework for behavior-aligned neural population decoding. BACT retains explicit preparatory initial-state encoding while addressing the limitations of recurrent architectures in existing behavior-aligned models. Experimental results show that BACT outperforms representative methods in most settings across the three datasets. Interpretability and visualization analyses suggest that BACT effectively leverages preparatory and execution-related information for neural decoding. Furthermore, inference latency analysis demonstrates the feasibility of real-time decoding on a modern GPU.

Despite these contributions, BACT has a relatively large number of trainable parameters (see Table~\ref{tab:nlb_results}). Future work will focus on developing lightweight architectures while maintaining decoding performance.

% In addition, a causal first-order velocity difference penalty is introduced to joint training to match consecutive velocity changes.  

\bibliographystyle{IEEEtran}
\bibliography{references}

\end{document}